\documentclass[conference]{IEEEtran}
\usepackage{times}

\usepackage[numbers]{natbib}
\usepackage[bookmarks=true]{hyperref}
\usepackage{graphicx}
\usepackage{booktabs}
\usepackage{stfloats}

\usepackage{xcolor}
\newif\ifshowcomments
\showcommentstrue
\definecolor{gscolor}{RGB}{0,90,220}

\IEEEoverridecommandlockouts
\begin{document}
\title{EVA: Geometry-Grounded Sparse Planning for Robotic Manipulation}
\author{Ziyao Wang, Risuning Xu, Ziyun Dai, Guoheng Sun, Ang Li}
\makeatletter
\def\@IEEEpubidpullup{0pt}
\makeatother
\IEEEpubid{\raisebox{-3\baselineskip}[0pt][0pt]{\scriptsize Ziyao Wang and Ang Li, Department of Electrical and Computer Engineering, University of Maryland, College Park. E-mail: \{ziyaow, angliece\}@umd.edu.}}

\maketitle

\begin{abstract}

Vision-language models (VLMs) can often reason several manipulation steps ahead from a single observation. However, without metric 3D information, these decisions are difficult to translate into executable motions. Existing VLM agents thus often alternate between planning and short motions, adding latency and underutilizing multi-step reasoning.
We present \textbf{EVA}, which grounds task-relevant regions and points in metric robot-frame coordinates from RGB-D observations. Using this geometry, the VLM specifies end-effector pose and gripper command sequences per round; a local controller executes them and reports outcomes for verification and replanning.
In a controlled ablation, multi-waypoint execution raises success from 69\% to 82\%. Across 3,000 paired LIBERO-PRO scenes with position or task perturbations, EVA achieves 83.2\% success (standard control-step limits) versus Guava's 64.4\% (native budget). EVA outscores Guava on all five physical tasks within evaluation budgets. EVA also cuts VLM calls (10.2 to 4.2 per episode in the ablation) and achieves a 5.2$\times$ real-world speedup over Guava (mean trial time: 58 vs.\ 301 seconds).

% gs{Change Guava to a vague term for the other baselines? As written, it looks like there is only one baseline}.
\end{abstract}

\IEEEpeerreviewmaketitle

% \begin{figure*}[!tbp]
%     \centering
%     \includegraphics[width=.9\textwidth]{Figures/timeline.pdf}
%     \caption{\textbf{Elapsed time for the two color-matching rollouts.} Bars show the order and duration of logged stages. Totals run through task completion for EVA and through the call limit for Guava.}
%     \label{fig:real-lid-timeline}
% \end{figure*}

\begin{figure*}[t]
    \centering
    \scalebox{1}[1]{\includegraphics[width=\textwidth]{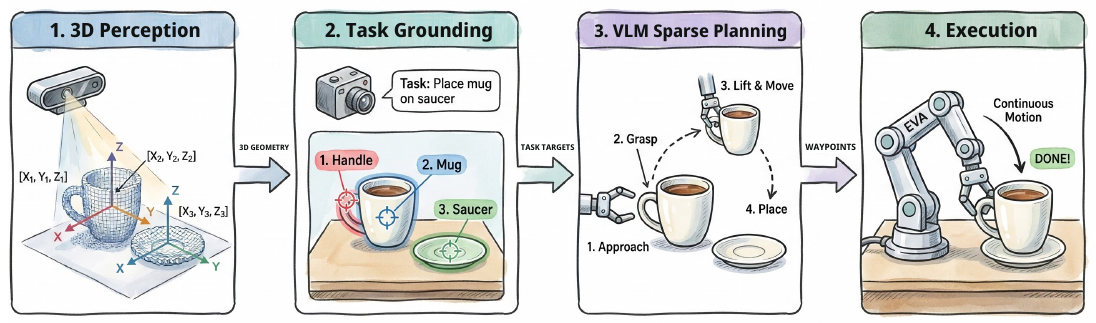}}
    \vspace{-0.5cm}
    \caption{One planning round of EVA. Given the instruction to place a mug on a saucer, EVA grounds task-relevant points and regions in 3D. The VLM uses the measured geometry to plan how to approach, grasp, lift, and place the mug. The robot controller executes the resulting sequence and returns feedback for the next round.}
    \label{fig:eva-overview}
\end{figure*}

\section{Introduction}
Vision-language-action (VLA) models and world action models (WAMs) map images, video, and language instructions directly to robot actions~\cite{kim2024openvla,wang2026openwam,pi2025pi05}. However, their strongest performance is typically confined to tasks, environments, and robot embodiments represented in their training or fine-tuning data~\cite{wang2026vision}. Deploying these models in unfamiliar settings remains difficult: robot datasets cover only a small fraction of real-world scenarios, and learning to predict actions from such data provides limited generalization to unseen scenes and instructions. General-purpose vision-language models (VLMs) offer a different source of generalization. Pretrained on large-scale image-text data, they can recognize objects in out-of-distribution scenes and reason about complex tasks~\cite{chen2023minigpt,fan2026captain,bai2025qwen3}. Recent work has equipped VLMs with perception and control tools, showing that VLMs can outperform VLA and WAM baselines on zero-shot manipulation benchmarks~\cite{liu2026guava,fu2026capx}. 
% These results point toward robotic systems capable of handling new everyday tasks without collecting demonstrations or training a new policy for each deployment.

Despite these gains in generalization, VLM agents remain too slow for many routine manipulation tasks. Each VLM call requires expensive visual reasoning and autoregressive generation, and this latency is amplified by a stepwise interaction loop. General-purpose VLMs can infer multi-step task structure from language and 2D images, but knowing what should happen next is different from producing an executable motion plan: the latter requires metric 3D positions, orientations, and clearances. Without direct access to this physical geometry, existing agents often compensate by executing a short motion, observing again, and repeatedly querying the model. The robot therefore moves conservatively and idles between calls, even when the VLM already understands the remaining semantic steps. We hypothesize that \textbf{explicit metric 3D grounding can convert the VLM's multi-step reasoning into executable multi-step manipulation plans, allowing each planning round to cover several motions while improving success and efficiency.}

We introduce EVA, a vision-language agent that \textbf{combines depth-based 3D grounding with sparse action planning.} EVA provides physical-world geometry through an interface aligned with the VLM's strengths in language and 2D visual reasoning: a numbered RGB image paired with metric 3D annotations. Depth measured by an RGB-D camera or estimated from images is transformed into the robot's coordinate frame and associated with the annotated regions. Given the instruction and this grounded representation, the VLM converts its multi-step task understanding into an ordered sequence of executable end-effector poses and gripper commands. The controller executes this sparse sequence using inverse kinematics and robot-state feedback, and returns the outcome after the sequence completes or terminates. By extending the executable planning horizon of each round, EVA avoids querying the VLM to decide every short motion independently.
On LIBERO-PRO, EVA improves task success by 18.8 percentage points over a state-of-the-art stepwise VLM agent and reduces mean episode wall time on scenes both agents solve. On a physical robot, EVA scores higher across all five tasks, cuts average trial time by 81\%, and uses about one-ninth as many VLM calls as our baseline.

Our contributions are as follows:
\begin{itemize}
    \item We present a depth-based 3D grounding method that converts 2D task-relevant points and regions identified by a VLM into metric 3D geometry in the robot's coordinate frame for manipulation planning.
    \item We develop a sparse planning and execution method that lets the VLM specify multiple poses in one round and the controller execute them in order without querying the model at each waypoint.
    \item Compared with a state-of-the-art stepwise VLM agent, EVA improves LIBERO-PRO success by 18.8 percentage points and cuts mean episode time by 60\% on scenes both agents solve. On a physical robot, EVA scores higher across all five tasks and cuts mean trial time by 81\%.
\end{itemize}

\section{Related Work}

A central question in VLM manipulation is how to turn high-level reasoning into motions a robot can execute. VoxPoser~\cite{huang2023voxposer} grounds language in 3D value maps, and MOKA~\cite{fang2024moka} selects keypoints and waypoints on marked images to improve the execution accuracy. CoPa and ReKep~\cite{huang2024copa,huang2025rekep} derive end-effector poses from geometric constraints. GeneralVLA~\cite{ma2026generalvla} uses a 3D path to guide a learned controller, while CaP-X~\cite{fu2026capx} has the agent write code that calls robot primitives and Guava~\cite{liu2026guava} interleaves model decisions with semantic actions. More recently, 3DWay~\cite{huang2026threeway} reconstructs waypoints from multiple views, CaPtain~\cite{fan2026captain} post-trains a coding agent, and Robo3D-VLM~\cite{qi2026robo3d} trains the VLM to reason directly in 3D. EVA gives the VLM explicit metric 3D annotations alongside images and instructions, then delegates execution of the ordered poses to a controller with local feedback. This reduces repeated VLM calls and improves task success in our execution ablation.

\section{Method}
\label{sec:method}

Given a language instruction and an RGB-D observation, EVA grounds the scene in metric 3D, plans an ordered sequence of end-effector poses, and executes it with local feedback (Fig.~\ref{fig:eva-overview}). We developed the agent on LIBERO development rollouts with fixed VLM weights. The VLM reviewed execution traces and outcomes to derive general guidance on grasping, clearance, and recovery. During evaluation, it retrieves relevant entries from the fixed library based on the instruction and scene.

\subsection{Depth-Based 3D Grounding}

EVA back-projects valid depth pixels into 3D using the camera intrinsics and transforms the resulting points into the robot's base frame. It separates regions above the work surface using depth discontinuities and estimates each region's position, size, and orientation. The VLM receives a numbered RGB image and a table of the corresponding measurements. The image lets the VLM identify which regions matter for the instruction, and the table tells it where those regions are relative to the robot.

The VLM can also query points that are not covered by the object table, such as a mug handle, a drawer handle, or a specific spot on a surface. It marks a pixel in the RGB image, and the grounding tool uses nearby depth measurements to estimate its 3D position. When enough valid depth is available, the tool also returns a surface normal and local shape.

\subsection{Sparse Action Planning}

Once the relevant geometry is available, the VLM specifies an ordered sequence of waypoints. Each waypoint gives a target position in the robot's base frame, a gripper approach direction, a closing axis, and the desired gripper state after arrival. The approach direction specifies where the fingers point, and the closing axis specifies the direction along which they close. EVA checks the proposed poses against the robot's workspace and reach limits before execution.
Using the measured geometry, the VLM specifies the key end-effector poses and their execution order in one planning round. The round may include additional VLM calls to request geometry or revise an invalid plan. Once the sequence is valid, the controller executes it with local feedback without querying the VLM at each waypoint.

\subsection{Execution and Replanning}

The controller moves the end effector through the waypoints in order and applies the gripper commands. It records whether each target was reached, whether motion stalled, and the measured finger gap after closing or while carrying an object. A waypoint can specify when to stop the sequence if the gripper closes on nothing and the remaining poses depend on a successful grasp. After execution, the VLM receives the before-and-after images, the updated geometry table, and the execution log. It uses this feedback to check the outcome of the task or plan a correction. The controller thus handles feedback, while the VLM replans the next sparse action sequence.

\section{Experiments}
\label{sec:exp}

\subsection{LIBERO Benchmarks Success Rates}
EVA uses FoundationStereo~\cite{wen2025foundationstereo} depth in the main LIBERO, LIBERO-Plus, and LIBERO-PRO experiments. It solves 89.75\% of 2,000 standard LIBERO~\cite{liu2023libero} episodes with fixed VLM weights and without training on LIBERO demonstrations. Success rates are 93.0\% on Spatial, 96.2\% on Object, 83.8\% on Goal, and 86.0\% on Long.

\begin{table*}[!t]
    \centering
    \small
    \caption{\textbf{Transfer to LIBERO-Plus and LIBERO-PRO.} Success rates (\%). Published VLA and WAM checkpoints were trained on standard LIBERO. Results are from Fei et al.~\cite{fei2025liberoplus}, Xin et al.~\cite{xin2026prismwam}, and Zhao et al.~\cite{zhao2026sanarobot}. PRO Mean gives equal weight to the four displayed perturbations and excludes environment changes. $^{\dagger}$EVA uses 2,016 stratified Plus episodes and 4,000 PRO episodes across these four perturbations.}
    \label{tab:libero-perturbations}
    \renewcommand{\arraystretch}{0.95}
    \begin{tabular*}{\textwidth}{@{\extracolsep{\fill}}llrrrrrr@{}}
        \toprule
        & & LIBERO-Plus & \multicolumn{5}{c}{LIBERO-PRO} \\
        \cmidrule(lr){3-3}\cmidrule(l){4-8}
        Method & Policy type & Overall & Object & Position & Semantic & Task & Mean \\
        \midrule
        OpenVLA~\cite{kim2024openvla} & VLA & 15.60 & 93.00 & 0.00 & 97.25 & 0.00 & 47.56 \\
        OpenVLA-OFT~\cite{kim2025oft} & VLA & 69.60 & 27.63 & 5.75 & 59.00 & 0.63 & 23.25 \\
        $\pi_{0.5}$~\cite{pi2025pi05} & VLA & 84.40 & 96.00 & 20.75 & 95.75 & 0.75 & 53.31 \\
        Fast-WAM~\cite{yuan2026fastwam} & WAM & 52.56 & 73.00 & 0.05 & 82.90 & 14.90 & 42.71 \\
        Cosmos Policy~\cite{kim2026cosmospolicy} & WAM & 82.20 & -- & -- & -- & -- & -- \\
        OpenWAM-$\alpha$~\cite{wang2026openwam} & WAM & 68.79 & 84.45 & 26.10 & 95.95 & 25.25 & 57.94 \\
        PrismWAM~\cite{xin2026prismwam} & WAM & 79.44 & 88.65 & 6.55 & 98.55 & 23.45 & 54.30 \\
        SANA-Robot-AR~\cite{zhao2026sanarobot} & WAM & \textbf{94.00} & 88.95 & 47.65 & 98.10 & 37.65 & 68.09 \\
        \midrule
        \textbf{EVA}$^{\dagger}$ & VLM agent & 77.38 & 72.50 & 73.65 & 82.75 & 79.15 & \textbf{77.01} \\
        \bottomrule
    \end{tabular*}
\end{table*}

% \subsection{Transfer to LIBERO-Plus and LIBERO-PRO}
Table~\ref{tab:libero-perturbations} compares zero-shot results when transferring to LIBERO-Plus~\cite{fei2025liberoplus} and LIBERO-PRO~\cite{zhou2025liberopro}. The baselines use LIBERO-trained checkpoints and follow their source protocols. On LIBERO-PRO, EVA achieves the highest mean in Table~\ref{tab:libero-perturbations} (77.01\%, up 8.92 percentage points over the strongest listed baseline), with the largest gains under position and task perturbations. On LIBERO-Plus, EVA reaches 77.38\%, below the best published result in the table (94.00\%).

\subsection{Comparison with VLM Agents}
Table~\ref{tab:libero-pro} compares EVA with Guava, CaP-Agent0, and CaPtain on LIBERO-PRO. Our paired Opus~5.5 comparison uses 3,000 shared initial scenes from Object, Goal, and Spatial (500 per suite and perturbation type). For our runs, an episode counts as successful if it satisfies the benchmark goal predicate at any step within the evaluation budget. EVA uses the standard control-step limits of 280 for Object, 300 for Goal, and 220 for Spatial. We score Guava both under its native cap of 25 action decisions and within these same control-step limits.

\begin{table*}[!b]
    \centering
    \small
    \caption{\textbf{VLM agents on LIBERO-PRO.} Success rates (\%). O, G, and S denote Object, Goal, and Spatial. Published rows use the source papers' protocols. Matched results use 50 trials per task and the standard suite-specific control-step limits. Native cap uses Guava's limit of 25 action decisions. CaP-Agent0 uses 3,000 episodes. CaPtain uses final-state success over 600 episodes.}
    \label{tab:libero-pro}
    \renewcommand{\arraystretch}{0.95}
    \begin{tabular*}{\textwidth}{@{\extracolsep{\fill}}lllrrrrrrrr@{}}
        \toprule
        & & & \multicolumn{4}{c}{Position perturbations} & \multicolumn{4}{c}{Task perturbations} \\
        \cmidrule(lr){4-7}\cmidrule(l){8-11}
        Agent & Backbone & Evaluation & O & G & S & Mean & O & G & S & Mean \\
        \midrule
        CaP-Agent0~\cite{fu2026capx} & Original setup & Published & 21.8 & 25.6 & 11.8 & 19.7 & 18.2 & 16.8 & 14.0 & 16.3 \\
        CaPtain~\cite{fan2026captain} & CaPtain-4B & Published & 100.0 & 54.0 & 89.0 & 81.0 & 98.0 & 40.0 & 90.0 & 76.0 \\
        \midrule
        Guava~\cite{liu2026guava} & Guava-4B & Published & 60.0 & 39.0 & 25.0 & 41.0 & 60.0 & 38.0 & 26.0 & 41.0 \\
        & Qwen3.5-4B & Published & 13.0 & 3.0 & 0.0 & 6.0 & 10.0 & 0.0 & 0.0 & 3.0 \\
        & GPT-5.4 & Published & 61.0 & 44.0 & 29.0 & 45.0 & 57.0 & 47.0 & 26.0 & 44.0 \\
        & Opus 5.5 & Native cap & 76.2 & 52.0 & 66.0 & 64.7 & 59.6 & 52.4 & 80.0 & 64.0 \\
        & Opus 5.5 & Matched & 0.0 & 0.2 & 0.0 & 0.1 & 0.0 & 0.4 & 0.0 & 0.1 \\
        \midrule
        \textbf{EVA} & Qwen3.5-4B & Matched & 70.4 & 32.4 & 54.4 & 52.4 & 71.4 & 33.4 & 65.2 & 56.7 \\
        & Opus 5.5 & Matched & 91.6 & 71.4 & 72.6 & 78.5 & 98.2 & 80.0 & 85.4 & \textbf{87.9} \\
        \bottomrule
    \end{tabular*}
\end{table*}

EVA succeeds in 2,496 of 3,000 episodes (83.2\%), compared with 1,931 (64.4\%) for Guava under its native cap, a gain of 18.8 percentage points. Guava averages 1,154 control steps per episode under its native cap. Only 3 episodes (0.1\%) reach the goal within the standard step limits. Among Guava's successful episodes, the median step of first success ranges from 362 to 874 across the six conditions.

\begin{figure*}[!t]
    \centering
    \includegraphics[width=\textwidth]{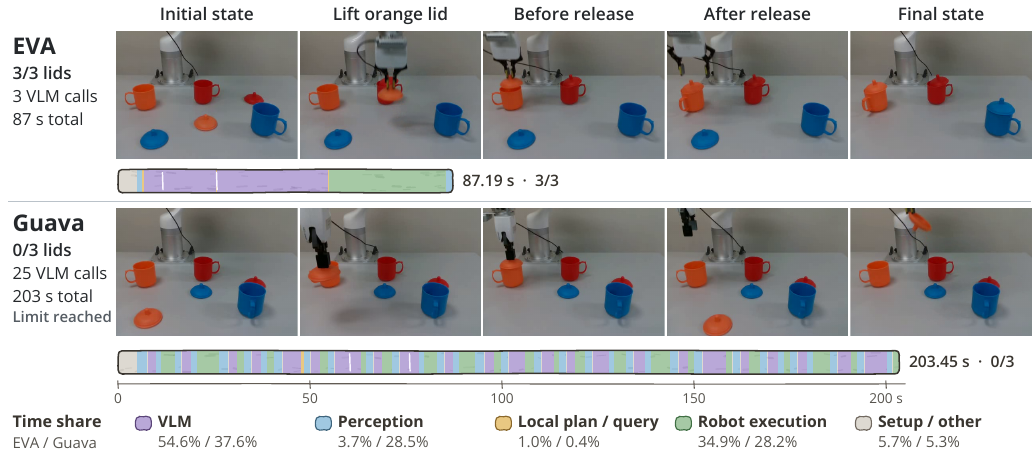}
    \vspace{-0.7cm}
    \caption{\textbf{Real-robot color matching with EVA and Guava.} The side-view frames show the orange-lid attempt and the final state for one rollout per method.}
    \label{fig:real-lid-comparison}
\end{figure*}

\begin{table}[!htbp]
    \centering
    \small
    \caption{\textbf{Efficiency on LIBERO-PRO with Opus 5.5.} Values are means over the 1,713 episode pairs solved by both agents. Speedup is the ratio of mean episode times.}
    \label{tab:libero-pro-efficiency}
    \renewcommand{\arraystretch}{0.95}
    \begin{tabular*}{\columnwidth}{@{\extracolsep{\fill}}lrr@{}}
        \toprule
        Metric & Guava & EVA \\
        \midrule
        Episode wall time (s) $\downarrow$ & 350.2 & 139.9 \\
        VLM request time (s) $\downarrow$ & 29.0 & 87.3 \\
        Control steps to first success $\downarrow$ & 610.8 & 117.2 \\
        VLM calls $\downarrow$ & 12.9 & 3.8 \\
        Input tokens & 106,438 & 119,470 \\
        Output tokens & 2,212 & 7,519 \\
        \midrule
        Speedup (Guava/EVA) & \multicolumn{2}{c}{$2.50\times$} \\
        \bottomrule
    \end{tabular*}
\end{table}

Table~\ref{tab:libero-pro-efficiency} compares EVA and Guava with Opus~5.5 on the 1,713 paired episodes that both agents solve under their respective budgets (the standard control-step limits for EVA and the native cap for Guava). Episode time is the full elapsed time from start to termination. Control steps are counted through the first successful state, excluding the 10 initial settling steps.
EVA reduces mean episode time from 350.2~s to 139.9~s ($2.50\times$) and uses about one-fifth as many control steps and one-third as many VLM calls. This speedup holds despite higher total VLM request time (87.3 vs.\ 29.0~s) and token counts. The ablation below isolates the effect of executing multiple waypoints between planning calls. 

% Input totals include cache reads and writes. Guava carries the conversation history across calls. EVA starts a fresh Claude Code session per request, which can involve multiple CLI turns that resend system instructions and tool definitions.

\begin{figure*}[!t]
    \centering
    \includegraphics[width=\textwidth]{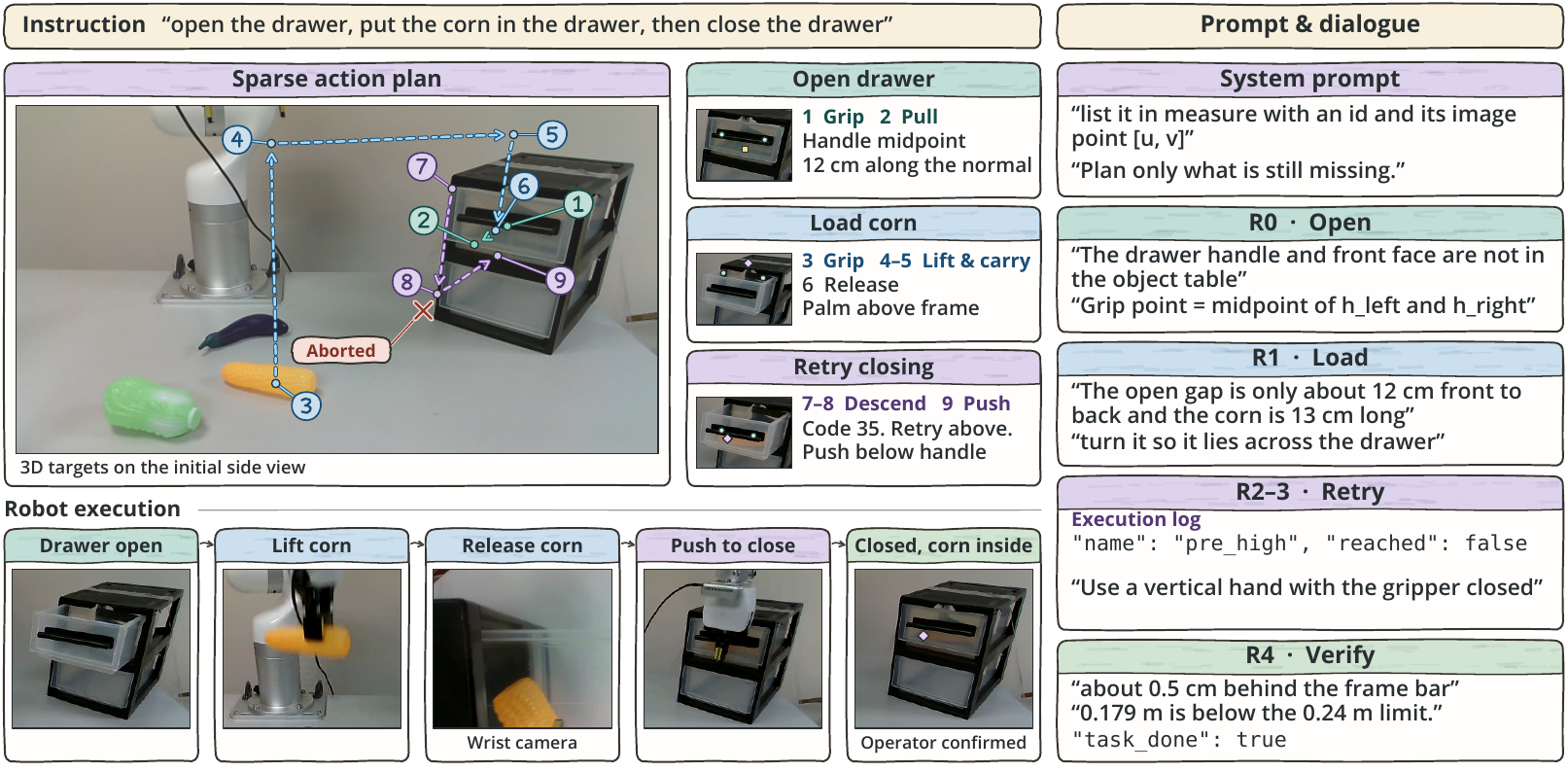}
    \caption{\textbf{Drawer manipulation and recovery on the real robot.} Numbered marks project the planned 3D targets onto the initial side view. Execution frames and excerpts from the model output and controller log show how EVA opens the drawer, loads the corn, and revises the closing motion after an aborted approach. The release frame uses the wrist camera.}
    \label{fig:real-case-study}
\end{figure*}

\begin{figure*}[!t]
    \centering
    \includegraphics[width=\textwidth]{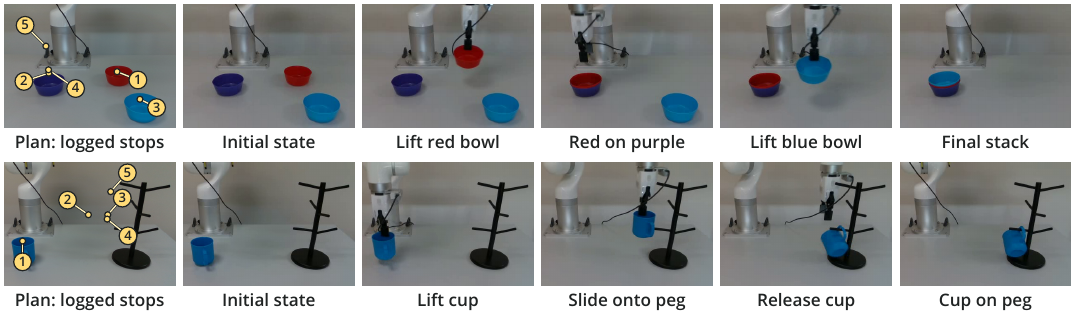}
    \vspace{-0.6cm}
    \caption{\textbf{Side-view rollouts of bowl stacking (top) and cup hanging (bottom).} Numbered stops from the execution log are overlaid on the initial observation, followed by side-view frames in time order.}
    \label{fig:real-side-view}
\end{figure*}

\begin{figure}[!htbp]
    \centering
    \includegraphics[width=\columnwidth]{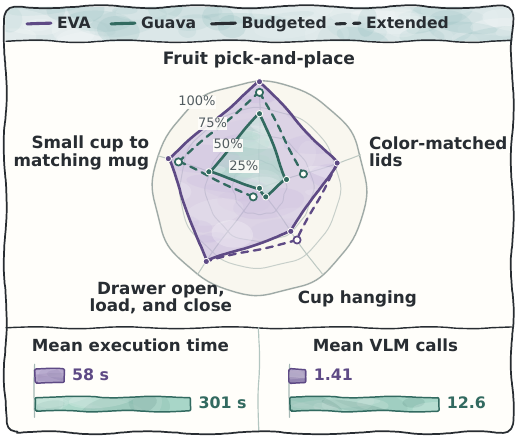}
    \caption{\textbf{Real-robot performance over five tasks.} Each method runs 20 trials per task. We score 60 individual lids and award half credit for partial drawer completion. Time and calls use all 100 budgeted trials per method. Guava's extended-budget cup-hanging score is unavailable.}
    \label{fig:real-performance}
\end{figure}

\subsection{Real-Robot Experiments}
\label{sec:real-experiments}

We use a UFACTORY 850 with a parallel-jaw gripper and two Intel RealSense D435 cameras. We register the fixed camera to the robot base using the wrist camera and shared tabletop objects. Both methods use the same control-step limits drawn from analogous LIBERO tasks. The extended setting removes these limits. Under the shared limits, EVA scores higher on all five tasks (Fig.~\ref{fig:real-performance}), including drawer manipulation (17/20 vs.\ 0/20 in success credit) and color-matched lids (46/60 vs.\ 16/60). With the limits removed, Guava completes 2/20 drawer trials and places 26/60 lids. Across all 100 budgeted trials per method, including failures, EVA averages 58~s and 1.41 VLM calls versus 301~s and 12.6 calls for Guava.

Figure~\ref{fig:real-lid-comparison} shows two illustrative lid-matching rollouts. EVA plans the three transfers together and caps all three cups in 87.19~s using three VLM calls. Guava repeatedly interleaves perception, inference, and execution. It reaches its 25-call limit after 203.45~s with no cup capped.

\textbf{Multi-stage execution and recovery} In Fig.~\ref{fig:real-case-study}, EVA measures the handle and drawer front. It uses the handle midpoint for the grasp and the front-face normal for the pull. After opening the drawer, EVA turns the corn across the opening to fit it inside. When the first closing approach fails, the execution log identifies the waypoint that was not reached. EVA replans the approach and pushes below the handle to close the drawer.

Figure~\ref{fig:real-side-view} shows bowl stacking as a qualitative example outside the five scored tasks and shows EVA guiding a cup handle onto a peg before release.

\begin{figure}[!htbp]
    \centering
    \includegraphics[width=\columnwidth]{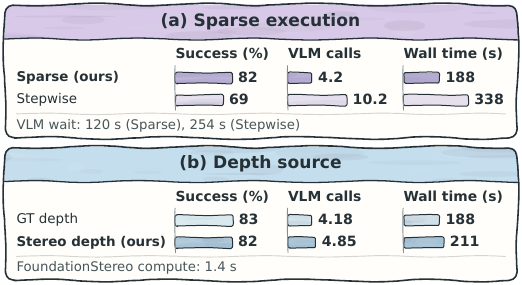}
    \caption{\textbf{Execution and depth ablations.} Each setting uses 50 Spatial and 50 Goal episodes. We fix FoundationStereo depth in (a) and use sparse execution throughout (b). Calls and times are per-episode means.}
    \label{fig:ablation}
\end{figure}

\subsection{Ablation Study}
Figure~\ref{fig:ablation} compares execution modes and depth sources. Sparse execution increases task success from 69\% to 82\% and reduces average VLM calls from 10.2 to 4.2 per episode. Average VLM waiting time drops from 254 to 120 seconds, and wall-clock time drops from 338 to 188 seconds, a 44\% reduction. With FoundationStereo depth, EVA succeeds in 82 of 100 episodes, compared with 83 using ground-truth depth. Stereo depth estimation takes 1.4 seconds per episode on average. Spatial/Goal success counts are 40/42 for Sparse, 33/36 for Stepwise, 40/43 for ground-truth depth, and 40/42 for FoundationStereo (50 trials per suite).

\begin{samepage}
\section{Conclusion}
\label{sec:conclusion}

EVA combines metric 3D grounding, sparse action planning, and feedback-based control for robotic manipulation. Metric geometry lets the VLM plan several motions in one round, and the controller executes them with local feedback. In paired LIBERO-PRO trials and on the real robot, EVA achieves higher success than Guava while reducing episode time and VLM calls. These results show how grounding and execution can work together to make VLM agents more effective and efficient. EVA's gains on LIBERO-PRO are largest under position and task perturbations, where changes in the scene or instruction can require different poses or a different action order. Future work will distill EVA’s planning capabilities into a lightweight VLM to reduce inference latency and support on-device deployment. We will train the lightweight planner on EVA rollout traces and test whether it preserves task success while reducing VLM request time.

\end{samepage}

\clearpage
\bibliographystyle{unsrtnat}
\bibliography{references}

@article{kim2025oft,
  author = {Moo Jin Kim and Chelsea Finn and Percy Liang},
  title = {Fine-Tuning Vision-Language-Action Models: Optimizing Speed and Success},
  journal = {arXiv preprint arXiv:2502.19645},
  year = {2025}
}

@article{pi2025pi05,
  author = {{Physical Intelligence} and Kevin Black and Noah Brown and others},
  title = {{$\pi_{0.5}$}: A Vision-Language-Action Model with Open-World Generalization},
  journal = {arXiv preprint arXiv:2504.16054},
  year = {2025}
}

@article{yuan2026fastwam,
  author = {Tianyuan Yuan and Zibin Dong and Yicheng Liu and Hang Zhao},
  title = {{Fast-WAM}: Do World Action Models Need Test-Time Future Imagination?},
  journal = {arXiv preprint arXiv:2603.16666},
  year = {2026}
}

@article{kim2026cosmospolicy,
  author = {Moo Jin Kim and Yihuai Gao and Tsung-Yi Lin and Yen-Chen Lin and Yunhao Ge and Grace Lam and Percy Liang and Shuran Song and Ming-Yu Liu and Chelsea Finn and Jinwei Gu},
  title = {{Cosmos Policy}: Fine-Tuning Video Models for Visuomotor Control and Planning},
  journal = {arXiv preprint arXiv:2601.16163},
  year = {2026}
}

@article{zhou2025liberopro,
  author = {Xueyang Zhou and Yangming Xu and Guiyao Tie and Yongchao Chen and Guowen Zhang and Duanfeng Chu and Pan Zhou and Lichao Sun},
  title = {{LIBERO-PRO}: Towards Robust and Fair Evaluation of Vision-Language-Action Models Beyond Memorization},
  journal = {arXiv preprint arXiv:2510.03827},
  year = {2025}
}

@article{liu2026guava,
  author = {Haowen Liu and Xirui Li and Shaoxiong Yao and Peng Shi and Tianyi Zhou and Jia-Bin Huang and Furong Huang and Jiayuan Mao},
  title = {{Guava}: Distilling Frontier {VLMs} into a Compact Agent through a Robotic Manipulation Harness},
  journal = {arXiv preprint arXiv:2606.18363},
  year = {2026}
}

@article{fu2026capx,
  author = {Letian Fu and Justin Yu and Karim El-Refai and Ethan Kou and Haoru Xue and Huang Huang and Wenli Xiao and Guanzhi Wang and Dantong Niu and Fei-Fei Li and Guanya Shi and Jiajun Wu and Shankar Sastry and Yuke Zhu and Ken Goldberg and {Linxi Jim Fan}},
  title = {{CaP-X}: A Framework for Benchmarking and Improving Coding Agents for Robot Manipulation},
  journal = {arXiv preprint arXiv:2603.22435},
  year = {2026}
}

@article{kim2024openvla,
  author = {Moo Jin Kim and Karl Pertsch and Siddharth Karamcheti and others},
  title = {{OpenVLA}: An Open-Source Vision-Language-Action Model},
  journal = {arXiv preprint arXiv:2406.09246},
  year = {2024}
}

@article{fei2025liberoplus,
  author = {Senyu Fei and Siyin Wang and Junhao Shi and others},
  title = {{LIBERO-Plus}: In-depth Robustness Analysis of Vision-Language-Action Models},
  journal = {arXiv preprint arXiv:2510.13626},
  year = {2025}
}

@article{xin2026prismwam,
  author = {Tianyu Xin and Wanqi Zhong and Bowen Hu and others},
  title = {{PrismWAM}: Decoupling State Representations in World Action Models},
  journal = {arXiv preprint arXiv:2610.26564},
  year = {2026}
}

@article{zhao2026sanarobot,
  author = {Yuyang Zhao and Zekai Li and Yicheng Pan and others},
  title = {{SANA-Robot}: Efficient World Action Model with Hybrid Memory},
  journal = {arXiv preprint arXiv:2611.28943},
  year = {2026}
}

@article{fan2026captain,
  author = {Fan, Yijia and He, Xilin and Jiang, Yilei and Wu, Dongming and Wang, Jiaxu and Yue, Xiangyu},
  title = {{CaPtain}: A Pipeline for Post-Training Code-as-Policy Robot Agents},
  journal = {arXiv preprint arXiv:2610.40799v1},
  year = {2026}
}

@inproceedings{fang2024moka,
  author = {Kuan Fang and Fangchen Liu and Pieter Abbeel and Sergey Levine},
  title = {{MOKA}: Open-World Robotic Manipulation through Mark-Based Visual Prompting},
  booktitle = {Robotics: Science and Systems},
  year = {2024}
}

@inproceedings{huang2023voxposer,
  author = {Wenlong Huang and Chen Wang and Ruohan Zhang and Yunzhu Li and Jiajun Wu and Li Fei-Fei},
  title = {{VoxPoser}: Composable {3D} Value Maps for Robotic Manipulation with Language Models},
  booktitle = {Conference on Robot Learning},
  year = {2023}
}

@article{huang2024copa,
  author = {Haoxu Huang and Fanqi Lin and Yingdong Hu and Shengjie Wang and Yang Gao},
  title = {{CoPa}: General Robotic Manipulation through Spatial Constraints of Parts with Foundation Models},
  journal = {arXiv preprint arXiv:2403.08248},
  year = {2024}
}

@inproceedings{huang2025rekep,
  author = {Wenlong Huang and Chen Wang and Yunzhu Li and Ruohan Zhang and Li Fei-Fei},
  title = {{ReKep}: Spatio-Temporal Reasoning of Relational Keypoint Constraints for Robotic Manipulation},
  booktitle = {Proceedings of the 8th Conference on Robot Learning},
  year = {2025}
}

@article{huang2026threeway,
  author = {Ziqin Huang and Yingyue Li and Chenyangguang Zhang and Ruida Zhang and Yuxin Chen and Gu Wang and Xingyu Liu and Masayoshi Tomizuka and Xiangyang Ji},
  title = {{3DWay}: Generalizing Robot Manipulation via {3D} Consistent Waypoints},
  journal = {arXiv preprint arXiv:2609.08224},
  year = {2026}
}

@article{ma2026generalvla,
  author = {Guoqing Ma and Siheng Wang and Zeyu Zhang and Shan Yu and Hao Tang},
  title = {{GeneralVLA}: Generalizable Vision-Language-Action Models with Knowledge-Guided Trajectory Planning},
  journal = {arXiv preprint arXiv:2602.04315},
  year = {2026}
}

@article{qi2026robo3d,
  author = {Mingchao Qi and Zihao Liu and Yuanjin Li and Jie Li and Yuebo Meng and Xing Liu and Zhengxiong Liu and Panfeng Huang},
  title = {{Robo3D-VLM}: Grounding Embodied Reasoning in {3D} for Robotic Manipulation},
  journal = {arXiv preprint arXiv:2611.38702},
  year = {2026}
}

@inproceedings{liu2023libero,
  author = {Bo Liu and Yifeng Zhu and Chongkai Gao and Yihao Feng and Qiang Liu and Yuke Zhu and Peter Stone},
  title = {{LIBERO}: Benchmarking Knowledge Transfer for Lifelong Robot Learning},
  booktitle = {Advances in Neural Information Processing Systems},
  year = {2023}
}

@inproceedings{wen2025foundationstereo,
  author = {Bowen Wen and Matthew Trepte and Joseph Aribido and Jan Kautz and Orazio Gallo and Stan Birchfield},
  title = {{FoundationStereo}: Zero-Shot Stereo Matching},
  booktitle = {IEEE/CVF Conference on Computer Vision and Pattern Recognition},
  year = {2025}
}

@article{wang2026openwam,
  author = {Yuran Wang and Siqiao Huang and Mingleyang Li and others},
  title = {{OpenWAM}: An Open, Modular Exploration Towards Systematic World-Action Model Pretraining},
  journal = {arXiv preprint arXiv:2609.07398},
  year = {2026}
}

@article{wang2026vision,
  title={Vision-Language-Action in Robotics: A Survey of Datasets, Benchmarks, and Data Engines},
  author={Wang, Ziyao and Wang, Bingying and Zhang, Hanrong and Du, Tingting and Chen, Tianyang and Sun, Guoheng and He, Yexiao and Shen, Zheyu and Ye, Wanghao and Li, Ang},
  journal={arXiv preprint arXiv:2604.23001},
  year={2026}
}

@article{chen2023minigpt,
  title={Minigpt-v2: large language model as a unified interface for vision-language multi-task learning},
  author={Chen, Jun and Zhu, Deyao and Shen, Xiaoqian and Li, Xiang and Liu, Zechun and Zhang, Pengchuan and Krishnamoorthi, Raghuraman and Chandra, Vikas and Xiong, Yunyang and Elhoseiny, Mohamed},
  journal={arXiv preprint arXiv:2310.09478},
  year={2023}
}

@article{bai2025qwen3,
  title={Qwen3-vl technical report},
  author={Bai, Shuai and Cai, Yuxuan and Chen, Ruizhe and Chen, Keqin and Chen, Xionghui and Cheng, Zesen and Deng, Lianghao and Ding, Wei and Gao, Chang and Ge, Chunjiang and others},
  journal={arXiv preprint arXiv:2511.21631},
  year={2025}
}

\end{document}